\documentclass[11pt,a4paper]{article}
\usepackage[T1]{fontenc}
\usepackage[utf8]{inputenc}
\usepackage[margin=23mm,top=22mm,bottom=24mm]{geometry}
\usepackage{amsmath,amssymb,mathpazo}
\usepackage[scale=0.91]{tgheros}
\usepackage[scale=0.90]{tgcursor}
\usepackage{microtype,graphicx,booktabs,multirow,adjustbox}
\usepackage{tikz}
\usetikzlibrary{arrows.meta}
\usepackage{caption}
\usepackage[section]{placeins}
\usepackage[numbers,sort&compress]{natbib}
\usepackage{xurl}
\usepackage[unicode,colorlinks=true,allcolors=blue]{hyperref}
\definecolor{ink}{HTML}{173750}
\definecolor{accent}{HTML}{00685F}
\hypersetup{pdftitle={LargeGS: Efficient Gaussian Splatting Training for Large-Scale UAV Scene Reconstruction},pdfauthor={Lin Chen, Yuhang Guo, Zhenyu Xia, Pengcheng Han, Shuhui Bu},pdfkeywords={UAV remote sensing; large-scale 3D reconstruction; 3D Gaussian splatting; novel view synthesis; host offloading},linkcolor=ink,citecolor=accent,urlcolor=accent}
\title{LargeGS: Efficient Gaussian Splatting Training for Large-Scale UAV Scene Reconstruction}
\author{Lin Chen, Yuhang Guo, Zhenyu Xia, Pengcheng Han, Shuhui Bu}
\date{}
\begin{document}
\begin{center}
{\LARGE\bfseries\color{ink}LargeGS: Efficient Gaussian Splatting Training\\[3pt]for Large-Scale UAV Scene Reconstruction\par}
\vspace{9pt}
{\large \href{https://orcid.org/0000-0001-8330-9369}{Lin Chen}$^{1,2}$\quad Yuhang Guo$^{1,2}$\quad Zhenyu Xia$^{1,2}$\quad \href{https://orcid.org/0009-0003-2426-6970}{Pengcheng Han}$^{1,2}$\quad \href{https://orcid.org/0000-0002-9853-8313}{Shuhui Bu}$^{1,2,*}$\par}
\vspace{5pt}
{\small $^{1}$ \,School of Aeronautics, Northwestern Polytechnical University, Xi'an 710072, China\\[2pt]$^{2}$ \,National Key Laboratory of Aircraft Configuration Design, Xi'an 710072, China\par}
\vspace{3pt}
{\small $^{*}$Correspondence: \href{mailto:bushuhui@nwpu.edu.cn}{bushuhui@nwpu.edu.cn}\par}
\end{center}
\noindent{\color{accent}\rule{\linewidth}{0.75pt}}\par
\begin{abstract}
Aerial surveys acquired by unmanned aerial vehicles (UAVs) can contain thousands of overlapping photographs. Reconstructing a large scene from these images with 3D Gaussian splatting enables interactive inspection from new viewpoints, but training can exceed the memory of a single graphics processing unit (GPU). Keeping appearance parameters and optimizer states in host memory alleviates this constraint at the cost of frequent data transfers and repeated copying. We propose LargeGS, a view-adaptive training pipeline that uses the Gaussians selected for each camera to organize appearance transfers and size temporary rendering buffers. Within this pipeline, a factored spherical harmonic gradient representation allows the host optimizer to update 48 color coefficients per Gaussian from six values per view. During density control, a lineage-based refinement algorithm tracks how Gaussians inherit appearance and rebuilds the higher-order appearance tables only once per refinement event. We evaluated LargeGS on two real UAV surveys from Mill19 and four synthetic configurations from MatrixCity. LargeGS trained 1.53 to 2.11 times as fast as a baseline using the same host offloading policy. Both systems produced similar image quality on held-out views. On Mill19 Building, training time fell from 59.7 to 28.3 minutes while mean peak GPU memory remained below 4.3 GiB. The number of Gaussians selected by individual cameras varied ninefold within this survey, even at a fixed resolution. This variation helps explain why the total population alone cannot predict the communication required for a view. On the larger synthetic aerial scene, LargeGS trained a model with 29.9 million Gaussians on a workstation where GPU-only training ran out of memory, at the cost of higher host memory use than the offloaded baseline.
\par\medskip\noindent\textbf{Keywords:} UAV remote sensing; large-scale 3D reconstruction; 3D Gaussian splatting; novel view synthesis; host offloading
\end{abstract}

\section{Introduction}

Remote sensing with unmanned aerial vehicles (UAVs) provides detailed views of terrain and built structures across large areas. A single survey can contain thousands of overlapping photographs acquired along successive flight lines~\cite{meganerf}. For visual inspection, an analyst may want to follow a road across several images or examine a slope from a viewpoint between camera positions. Reconstructing the scene with 3D Gaussian splatting (3DGS) makes it possible to render such views interactively~\cite{kerbl3Dgaussians,rsreview2026}.

The challenge is to train a single model that covers the entire survey on the available hardware. Overlap between adjacent photographs supports camera registration, yet each photograph observes only a fraction of the scene. The trainer updates the model from one view at a time while retaining parameters and optimizer states for surfaces across all flight lines. As density control adds Gaussians to represent finer detail, the memory required for this persistent state can grow far beyond that of the initial point cloud.

On the Mill19 Building survey, for example, training starts from 1.99 million points reconstructed by structure from motion (SfM) and ends with nearly eight million Gaussians. At this scale, storing 48 spherical harmonic (SH) color coefficients, opacity and two Adam moments per parameter requires about 4.7\,GB in single precision. Geometry, gradients and rendering buffers require additional space. On the larger MatrixCity aerial configuration~\cite{matrixcity}, our GPU-only trainer ran out of memory on a 48\,GB GPU as density control expanded the optimizer state.

One way to fit larger scenes on a single GPU is to keep the appearance parameters and their optimizer states in host memory. GS-Scale~\cite{gsscale} keeps geometry on the GPU and transfers only the appearance rows selected for the current camera. On Building, this reduces mean peak GPU memory from 11.34\,GiB for GPU-only training in gsplat~\cite{gsplat2024} to 4.27\,GiB. Yet the same 30,000 updates take 59.7 minutes instead of 25.5. This tradeoff raises a question: \emph{How much of the data moved during training is actually needed to update appearance?}

The cost of offloading varies from one photograph to the next. The number of Gaussians selected for a view determines how much appearance data the renderer needs, while their projected footprints determine how much temporary storage it requires. Even after selection, the GPU returns a separate gradient for each SH coefficient, although all coefficients of a Gaussian share the same viewing direction and color derivatives. Density control introduces another source of data movement: cloning, splitting and pruning can each copy the entire set of higher-order coefficients and their optimizer states, even for Gaussians whose appearance never changes during those edits.

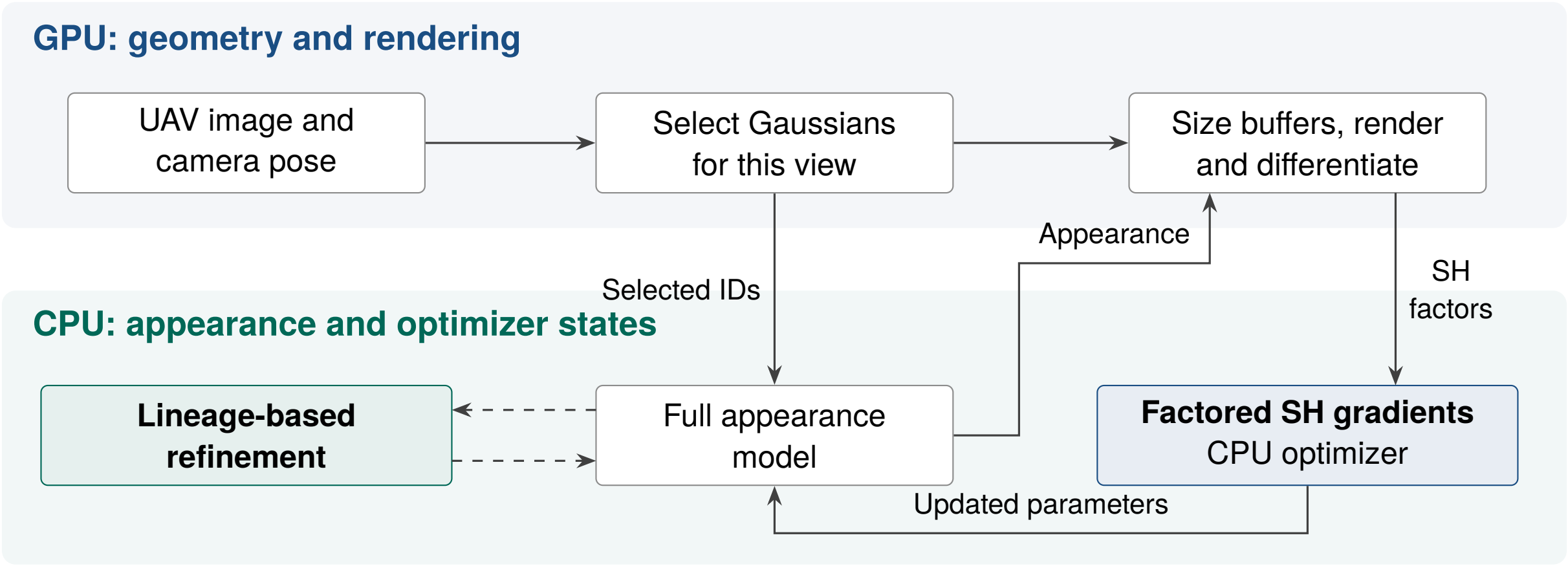
\begin{figure}[!htbp]
\centering
\begin{tikzpicture}[x=1cm,y=1cm,font=\small\sffamily,
  block/.style={draw=black!45,rounded corners=2pt,align=center,fill=white,
    minimum width=3.65cm,minimum height=1.02cm,inner sep=3pt},
  flow/.style={-{Stealth[length=2mm]},semithick,draw=black!75},
  heading/.style={anchor=west,font=\sffamily\bfseries},
  note/.style={font=\footnotesize\sffamily,align=center}]
\definecolor{factor}{RGB}{26,78,131}
\definecolor{lineage}{RGB}{0,104,87}
\fill[factor!5,rounded corners] (0,3.44) rectangle (16,5.75);
\fill[lineage!5,rounded corners] (0,0) rectangle (16,2.8);
\node[heading,text=factor] at (.18,5.35) {GPU: geometry and rendering};
\node[heading,text=lineage] at (.18,2.43) {CPU: appearance and optimizer states};
\node[block] (camera) at (2.5,4.31) {UAV image and\\camera pose};
\node[block] (select) at (7.9,4.31) {Select Gaussians\\for this view};
\node[block] (render) at (13.35,4.31) {Size buffers, render\\and differentiate};
\node[block,draw=lineage,minimum width=4.2cm,fill=lineage!10] (refine) at (2.5,1.32) {\textbf{Lineage-based}\\\textbf{refinement}};
\node[block] (state) at (7.9,1.32) {Full appearance\\model};
\node[block,draw=factor,fill=factor!10,minimum width=4.3cm] (update) at (13.35,1.32) {\textbf{Factored SH gradients}\\CPU optimizer};
\draw[flow] (camera) -- (select);
\draw[flow] (select) -- (render);
\draw[flow] (select.south) -- node[note,left]{Selected IDs} (state.north);
\draw[flow] (state.east) -- (10.4,1.32) -- (10.4,3.08) -- node[note,above]{Appearance} (12.35,3.08) -- (12.35,3.8);
\draw[flow] (14.25,3.8) -- node[note,right]{SH\\factors} (14.25,1.83);
\draw[flow] (update.south) -- (13.35,.32) -- node[note,above]{Updated parameters} (7.9,.32) -- (state.south);
\draw[flow,dashed] (6.075,1.58) -- (4.6,1.58);
\draw[flow,dashed] (4.6,1.06) -- (6.075,1.06);
\end{tikzpicture}
\caption{LargeGS training for a single survey model. Each view requires only a subset of appearance parameters on the GPU. Solid arrows show the per-view update, including the return of SH gradient factors. Dashed arrows show how periodic refinement reorganizes the appearance model in host memory.}
\label{fig:method}
\end{figure}

We propose \textbf{LargeGS}, a system that accelerates large-scale 3DGS training on a single GPU while keeping appearance parameters and their optimizer states in host memory (Figure~\ref{fig:method}). Our key observation is that a compact description of an update can replace much of the data transferred or copied during training. Our main contributions are as follows:
\begin{itemize}
\item We design a \textbf{view-adaptive training pipeline} for large outdoor scenes on a single GPU. The pipeline coordinates the transfer of selected appearance parameters with workload-balanced rendering and adapts temporary GPU storage to the current view. This reduces training time while keeping the full appearance model and its optimizer states in host memory.
\item We propose a \textbf{factored SH gradient representation} that reduces GPU-to-CPU communication without sacrificing the model's capacity to represent view-dependent color. At SH degree three, the CPU optimizer can update all 48 coefficients of each Gaussian from just six values per view.
\item We introduce a \textbf{lineage-based refinement algorithm} that eliminates repeated copies of appearance data during density control. By tracking how Gaussians inherit appearance across successive edits, we reorganize higher-order coefficients and their optimizer states only once per refinement event.
\end{itemize}

We evaluate LargeGS on two UAV surveys from Mill19 and examine how the number of Gaussians selected by a camera varies within and between surveys. Relative to GS-Scale, LargeGS reduced training time from 59.7 to 28.3 minutes on Building and from 44.3 to 23.1 minutes on Rubble at similar overall image quality. Four synthetic MatrixCity configurations extend the evaluation to larger initial point clouds and different viewing geometries. Across all six configurations, LargeGS achieved $1.53$--$2.11\times$ speedups over GS-Scale. On the larger MatrixCity aerial configuration, where GPU-only training ran out of memory, LargeGS finished with 29.9 million Gaussians and a mean peak GPU footprint of 10.54\,GiB.

\section{Related Work}\label{sec:related}

\subsection{Large-Scale Reconstruction from Aerial Imagery}

In an aerial survey, neighboring photographs often share much of their content, whereas images acquired at opposite ends of the survey may have little in common. This locality makes spatial partitioning a natural way to scale neural radiance fields~\cite{nerf}. Mega-NeRF assigns observations to spatially specialized networks for large aerial captures~\cite{meganerf}, while Block-NeRF trains separate radiance fields for blocks of an urban environment~\cite{blocknerf}.

With explicit Gaussians, partitioning also determines which cameras supervise each group of primitives. VastGaussian assigns cameras and points to cells using visibility and merges the cells after optimization~\cite{vastgaussian}. HUG combines visibility-based partitioning with hierarchical training for aerial scenes~\cite{hug}. A related question is how much detail to render at a given distance. Kerbl et al.~\cite{hierarchicalgs} consolidate independently trained regions into a hierarchy, while CityGaussian uses a global scene prior for training and selects levels of detail by block at rendering time~\cite{citygaussian}.

The reconstruction objective depends on the intended remote sensing product~\cite{rsreview2026}. CityGaussianV2 uses depth regression and a modified densification rule to improve surface reconstruction~\cite{citygaussianv2}. ARSGaussian uses airborne LiDAR to constrain the growth of Gaussians~\cite{arsgaussian}, and Yan et al.~\cite{orthogs2026} adapt density control and orthographic rendering for UAV orthophoto generation. We focus on perspective inspection from new viewpoints. We train one model per survey from registered images and measure the time and memory needed to achieve comparable image quality at withheld camera poses.

\subsection{Model Size and Training Memory}

The size of a saved model and the peak memory needed to train it are different constraints. LightGaussian prunes a trained model, distills its view-dependent color into a lower SH degree and quantizes the result~\cite{lightgaussian}. Reducing the number of stored coefficients can also begin during optimization. Papantonakis et al.~\cite{reducedgs} adapt the number of SH bands to individual Gaussians and combine this with pruning and quantization. These approaches reduce the amount of data needed to store and transmit the reconstructed scene.

Other methods directly constrain the model during training. Taming 3DGS guides densification toward a prescribed population~\cite{taming3dgs}, Speedy-Splat integrates pruning with more precise localization of projected Gaussians~\cite{speedysplat}, and ContraGS trains a codebook representation without requiring fewer primitives~\cite{contrags}. LargeGS instead reduces the data needed to \emph{update} a given model. For example, a Gaussian can retain all 48 degree-three color coefficients even when the optimizer receives only six values describing their gradients.

\subsection{Distributed Training and Host Offloading}

When the training state exceeds the capacity of one GPU, a system can distribute the work across devices. DOGS trains local models and enforces agreement on Gaussians shared across blocks~\cite{dogs}. Grendel partitions the parameters and image computation of a single model across GPUs, exchanging the Gaussians needed by each pixel partition~\cite{grendel}. On a single workstation with one GPU, host memory provides an alternative place to store parameters and optimizer states.

The benefit of host offloading depends on which parameters the next update will access. ZeRO-Offload moves optimizer computation and state to the CPU to reduce GPU memory use during neural network training~\cite{zerooffload}. For sparsely accessed embedding tables, ScratchPipe uses upcoming requests to prefetch the needed entries~\cite{scratchpipe}. In 3DGS, camera pose and the evolving geometry determine which Gaussians enter each view. Density control can also change the identity and order of the stored entries.

GS-Scale keeps geometry on the GPU for frustum culling and stores appearance parameters and their Adam moments on the CPU. It forwards selected parameters for the next view and defers updates to reduce unnecessary host accesses~\cite{gsscale}. CLM exploits overlap between views: it schedules microbatches to reuse Gaussians in GPU memory and starts the CPU update for a Gaussian after its last use in a batch~\cite{clm2026}.

View selection and caching reduce the number of Gaussians transferred and the frequency of those transfers. LargeGS addresses two costs that remain. For each selected Gaussian, it reduces the amount of gradient data returned to the CPU. During density control, it reduces the number of times the CPU copies appearance data across successive edits.

\subsection{Efficient Differentiable Rendering}

The projected footprint of a Gaussian determines how many image tiles it intersects and how many pixels contribute to its gradient. FlashGS uses precise intersection tests to avoid redundant tile assignments and adapts scheduling to the projected footprint~\cite{flashgs}. During backpropagation, DISTWAR combines gradient contributions within a warp to reduce contention on atomic updates~\cite{distwar}.

FasterGS~\cite{fastergs2026} divides each tile's depth-ordered list of Gaussians into groups for parallel processing. Its backward pass accumulates pixel contributions for each Gaussian and then evaluates parameter gradients in parallel across Gaussians. This separation provides a natural point to reduce communication: once the GPU has accumulated the color derivatives, it can send them to the host before expanding them into SH coefficient gradients. LargeGS implements this transfer using the FasterGS rasterizer and the training infrastructure of gsplat~\cite{gsplat2024}.

\section{Materials and Methods}\label{sec:measurement}\label{sec:experiments}

\subsection{View Locality and Model Growth in Aerial Surveys}\label{sec:background}

The final LargeGS model of Mill19 Building contains nearly eight million Gaussians. At the same image resolution, one held-out camera selects about 150,000 of them, while another selects 1.35 million (Figure~\ref{fig:extent}). An update from the second view would therefore require about nine times as much SH gradient data as an update from the first, even though both views use the same model.

Let $M_t$ denote the number of Gaussians selected by frustum culling for image $t$ and $N_t$ the total number in the model. At a fixed SH degree, the GPU returns gradient data for $M_t$ Gaussians. Density control can instead require the CPU to reorganize appearance data for all $N_t$ Gaussians, including those outside the current view. Even splitting a few Gaussians can trigger a full copy of the appearance tables.

This distinction motivates two ways to reduce data movement: send fewer values per selected Gaussian and rebuild the full appearance tables fewer times during refinement.

The largest component of the model describes how color varies with viewing direction. For Gaussian $i$ and color channel $c$, the color before clamping is~\cite{kerbl3Dgaussians}
\begin{equation}
 \widetilde c_{ic}(d_i)=\tfrac12+\sum_{k=0}^{K_l-1}s_{ikc}Y_k(d_i),\qquad K_l=(l+1)^2,
 \label{eq:color}
\end{equation}
where $d_i$ points from the camera to the Gaussian center, $s_{ikc}$ is a learned coefficient and $Y_k$ is a real spherical harmonic basis function. At degree $l=3$, each Gaussian has 48 color coefficients. Three describe its direction-independent color and the other 45 describe its appearance from different viewpoints.

\begin{table}[!htbp]
\centering
\caption{Persistent storage per Gaussian at SH degree three. Each parameter and its two Adam moments use single precision.}
\label{tab:state}
\begin{adjustbox}{max width=\linewidth}
\begin{tabular}{@{}lrrl@{}}
\toprule
Field & Parameters & Bytes & Location\\
\midrule
Opacity & 1 & 12 & CPU\\
Constant color & 3 & 36 & CPU\\
Higher-order color & 45 & 540 & CPU\\
Geometry & 10 & 120 & GPU\\
\midrule
Total & 59 & 708 & \\
\bottomrule
\end{tabular}
\end{adjustbox}
\end{table}

The higher-order coefficients and their Adam moments account for 540 of the 588 bytes of appearance data per Gaussian (Table~\ref{tab:state}). At 30 million Gaussians, these values alone occupy 16.2\,GB. Storing them on the CPU frees GPU memory, but the cost of accessing them depends on the operation. A single image produces gradients for the selected Gaussians. A refinement that splits even a small fraction of the model can force the trainer to rebuild the entire table.

\subsection{View-Adaptive Training Pipeline}\label{sec:method}

Selecting Gaussians for a camera view requires their geometry but not their color or opacity. We therefore keep geometry on the GPU and store appearance parameters and their Adam moments in host memory. While the GPU computes gradients for the current image, the CPU prepares the next view by predicting and transferring only the appearance parameters of the Gaussians selected for that camera~\cite{gsscale}.

LargeGS also uses this selection to size the temporary buffers for rendering (Figure~\ref{fig:method}). The number of selected Gaussians determines how many appearance values to transfer, but the storage needed by the workload-balanced rasterizer~\cite{fastergs2026} depends on how many image tiles their projected footprints intersect. We use the selected population as an initial estimate and expand the buffers if the view generates more intersections than expected. This avoids reserving the maximum capacity for every view.

Splitting or removing a Gaussian can change the indices of other Gaussians. To keep each gradient associated with the Gaussian that produced it, LargeGS completes pending updates before refinement and repeats selection for the next camera on the revised model.

\subsection{Factored SH Gradient Representation}\label{sec:fused}

\subsubsection{What a Single View Determines}

A Gaussian may cover thousands of pixels across several image tiles, yet its color depends on a single viewing direction. Once the renderer has accumulated the pixel contributions, the SH gradients of different Gaussians can be computed independently. We use this independence to move the expansion of SH gradients from the GPU to the CPU optimizer.

Let $g_{ic}=\partial\mathcal L/\partial\widetilde c_{ic}$ denote the accumulated color derivative for Gaussian $i$ and channel $c$, including the effect of clamping. Differentiating Equation~\ref{eq:color} gives
\begin{equation}
 \frac{\partial\mathcal L}{\partial s_{ikc}}=Y_k(d_i)g_{ic},\qquad
 \mathbf H_i=\mathbf y(d_i)\mathbf g_i^{\mathsf T},
 \label{eq:shfactor}
\end{equation}
where $\mathbf y(d_i)$ contains the $K_l$ active basis values and $\mathbf g_i$ contains the three color derivatives. The $K_l\times 3$ gradient matrix $\mathbf H_i$ has rank at most one. Moreover, the CPU can recover the entire basis vector from the three components of $d_i$. The GPU therefore needs to send neither the matrix nor the basis vector.

\begin{figure}[!htbp]
\centering
\begin{tikzpicture}[x=1cm,y=1cm,font=\small\sffamily,
  flow/.style={-{Stealth[length=2mm]},semithick,draw=black!65},
  box/.style={rounded corners=2pt,draw=black!40,align=center,fill=white,inner sep=5pt}]
\definecolor{shblue}{RGB}{26,78,131}
\definecolor{shgreen}{RGB}{0,104,87}
\fill[black!4,rounded corners] (0,2.35) rectangle (16,4.55);
\fill[shblue!5,rounded corners] (0,0) rectangle (16,2.2);
\node at (4.6,4.9) {\textbf{GPU}};
\node at (8,4.9) {\textbf{Transfer per Gaussian}};
\node at (13.07,4.9) {\textbf{CPU}};
\node[anchor=west] at (.15,3.45) {\textbf{Explicit}};
\node[anchor=west,text=shblue] at (.15,1.1) {\textbf{Factored}};
\node[box] (matrix) at (4.45,3.45) {Evaluate all\\SH gradients};
\node[box] (factors) at (4.45,1.1) {Retain $\mathbf g_i$ and $d_i$};
\foreach \c in {0,1,2}{
  \foreach \k in {0,...,15}{
    \fill[black!54] (6.4+.20*\k,3.47+.2*\c) rectangle ++(.17,.17);
  }
  \fill[shblue] (7.25+.2*\c,1.27) rectangle ++(.17,.17);
  \fill[shgreen] (8.15+.2*\c,1.27) rectangle ++(.17,.17);
}
\node at (8,3.02) {48 values (192 B)};
\node[text=shblue] at (8,.76) {\textbf{6 values (24 B)}};
\node[box] (dense) at (11.54,3.45) {Write gradient\\table};
\node[box] (adam) at (14.58,3.45) {Read table\\and update};
\node[box,draw=shblue,minimum width=5cm] (direct) at (13.07,1.1) {Reconstruct gradients\\inside the optimizer};
\draw[flow] (matrix) -- (6.15,3.45);
\draw[flow] (factors) -- (6.15,1.1);
\draw[flow] (9.8,3.45) -- (dense);
\draw[flow] (dense) -- (adam);
\draw[flow] (9.8,1.1) -- (direct);
\end{tikzpicture}
\caption{Two ways to update the same 48 SH coefficients for one view. Each square represents one FP32 value. The factored representation transfers three color derivatives (blue) and three direction components (green). Reconstructing the gradients inside the optimizer also eliminates a write and a read of the expanded gradient table.}
\label{fig:shtransfer}
\end{figure}
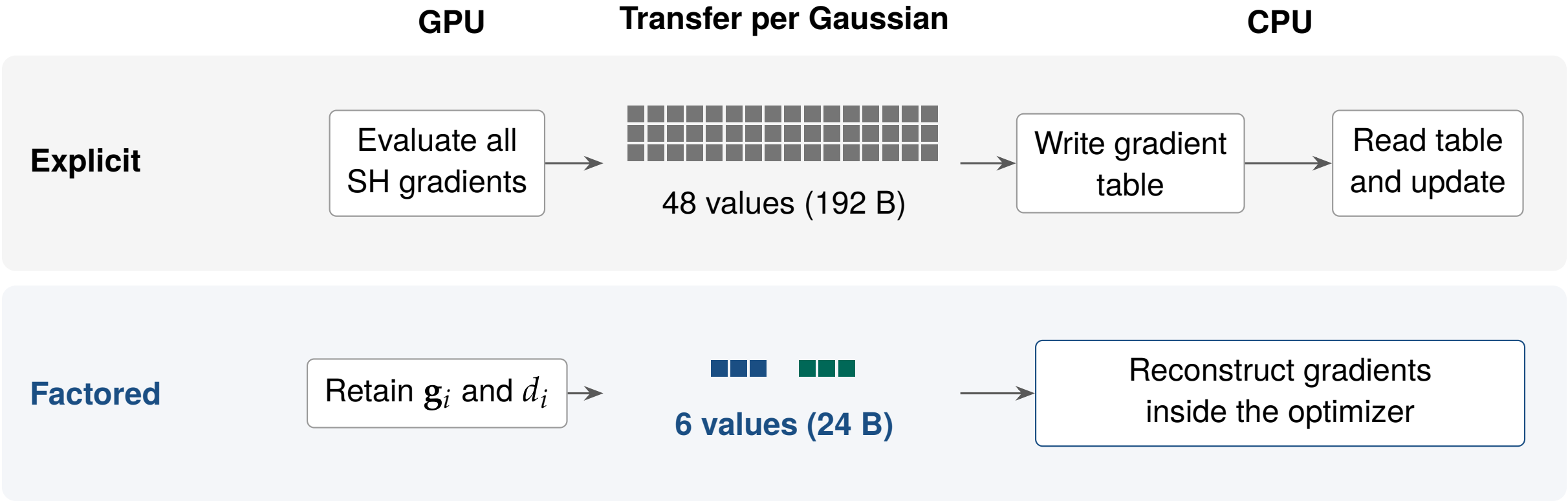

At degree three, an explicit return requires $16\times 3$ floating-point values per Gaussian. LargeGS sends just $\mathbf g_i$ and $d_i$, reducing the SH gradient transfer for a view from $192M_t$ to $24M_t$ bytes in single precision (Figure~\ref{fig:shtransfer}). At degree zero the constant basis needs no direction, so only the three color derivatives cross the interface. These counts exclude opacity and row indices.

We retain the viewing direction from the forward pass and compute the contribution of color to position gradients on the GPU. The six-value representation applies to a single view. If multiple cameras contribute to the same update, their directions generally differ, so the optimizer must sum the corresponding outer products before applying Adam.

\subsubsection{Reconstructing Gradients inside the Optimizer}

Transferring six values instead of 48 solves only part of the problem. Expanding the factors into a dense gradient table on the CPU would first write and then read 192 bytes for each selected Gaussian at degree three. For a view selecting one million Gaussians, these two accesses amount to 384\,MB of logical reads and writes, compared with 168\,MB saved across the GPU--CPU link. The two costs depend on different memory systems.

LargeGS parallelizes the appearance update across Gaussians on the CPU. Each worker evaluates Equation~\ref{eq:shfactor} for its assigned Gaussians and uses the resulting gradients immediately in the Adam update. This avoids writing and rereading a shared coefficient-gradient table while retaining the same trainable coefficients and moments. The GPU computes and applies the geometry updates separately.

A Gaussian outside the current view receives no gradient from the image, but its previous Adam moments can still change its appearance~\cite{adam}. When a deferred update is due for such a Gaussian, the CPU optimizer uses a zero current gradient rather than skipping the update~\cite{gsscale}. No gradient data need to cross the GPU--CPU link for that Gaussian.

\subsection{Lineage-Based Refinement}\label{sec:design}

Density control changes the population of Gaussians by cloning, splitting and pruning. A conventional implementation rebuilds contiguous parameter and optimizer tables after each edit. A Gaussian can therefore be copied several times before the next image is rendered, even if it survives the entire sequence unchanged.

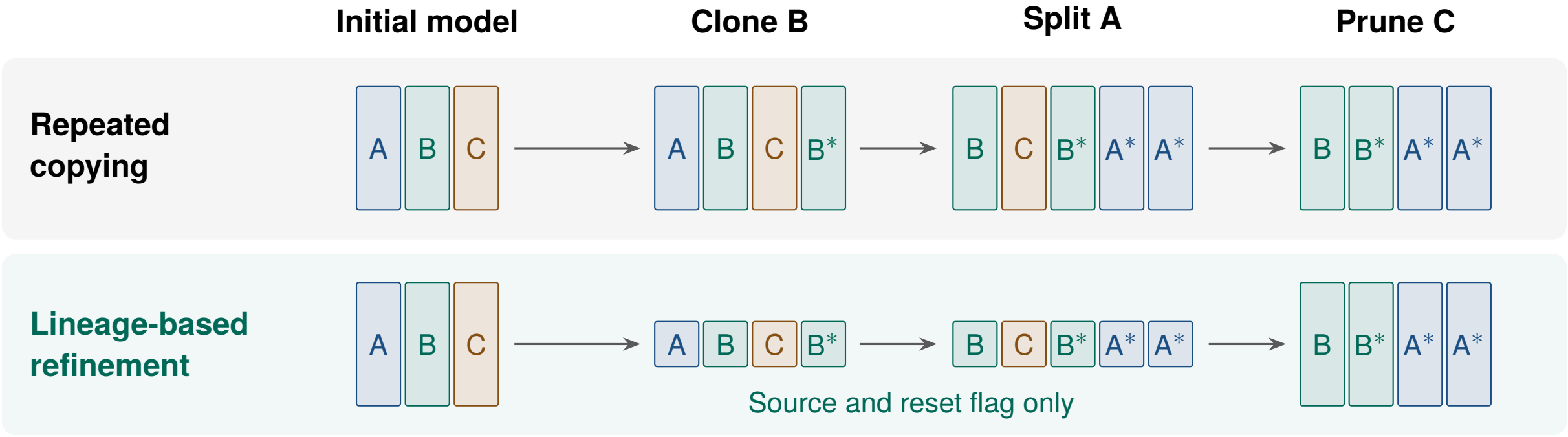
\begin{figure}[!htbp]
\centering
\begin{tikzpicture}[x=1cm,y=1cm,font=\small\sffamily,
  flow/.style={-{Stealth[length=1.8mm]},draw=black!65,semithick}]
\definecolor{srcA}{RGB}{26,78,131}
\definecolor{srcB}{RGB}{0,104,87}
\definecolor{srcC}{RGB}{133,79,20}
\fill[black!4,rounded corners] (0,2.27) rectangle (16,4.12);
\fill[srcB!5,rounded corners] (0,.27) rectangle (16,2.12);
\node[anchor=west,align=left] at (.15,3.2) {\textbf{Repeated}\\\textbf{copying}};
\node[anchor=west,align=left,text=srcB] at (.15,1.2) {\textbf{Lineage-based}\\\textbf{refinement}};
\foreach \x/\title in {4.35/Initial model,7.65/Clone B,10.95/Split A,14.25/Prune C}{
  \node at (\x,4.5) {\textbf{\title}};
}
\newcommand{\stateblock}[4]{%
  \foreach \src/\flag [count=\idx from 0] in {#4}{%
    \pgfmathsetmacro{\xx}{#1+0.50*\idx}%
    \draw[draw=src\src,fill=src\src!15,rounded corners=.7pt]
      (\xx-.225,#2-#3) rectangle (\xx+.225,#2+#3);
    \node[font=\footnotesize\sffamily,text=src\src,inner sep=0pt] at (\xx,#2) {\src\ifnum\flag=1\relax$^{*}$\fi};}}
\foreach \yy in {3.2,1.2}{
  \stateblock{3.85}{\yy}{.63}{A/0,B/0,C/0}
  \stateblock{13.50}{\yy}{.63}{B/0,B/1,A/1,A/1}
  \draw[flow] (5.24,\yy) -- (6.53,\yy);
  \draw[flow] (8.77,\yy) -- (9.56,\yy);
  \draw[flow] (12.34,\yy) -- (13.13,\yy);
}
\foreach \yy/\hh in {3.2/.63,1.2/.23}{
  \stateblock{6.90}{\yy}{\hh}{A/0,B/0,C/0,B/1}
  \stateblock{9.95}{\yy}{\hh}{B/0,C/0,B/1,A/1,A/1}
}
\node[font=\footnotesize\sffamily,text=srcB] at (9.3,.58) {Source and reset flag only};
\end{tikzpicture}
\caption{Tracing appearance through three edits. Letters identify the original Gaussian. Tall blocks contain higher-order coefficients and Adam moments; short blocks record only lineage. An asterisk marks a new Gaussian whose moments start at zero. The original B and its clone therefore share coefficients but not optimizer history. Both methods produce the same final tables.}
\label{fig:inheritance}
\end{figure}

Our approach relies on a distinction between geometry and appearance. A split changes geometry immediately, but each child inherits its higher-order SH coefficients from a single parent. The strategy we use chooses edits without inspecting these coefficients or their moments. We can therefore apply the edits to geometry while recording the origin of each Gaussian's appearance. Only the final population needs a new set of appearance tables (Figure~\ref{fig:inheritance}).

\subsubsection{Preserving Coefficients and Optimizer History}

A Gaussian and its clone initially have the same color coefficients but different optimizer histories. The original retains its Adam moments, whereas the clone starts with zero moments. To preserve both outcomes, we define the \emph{lineage} of an output Gaussian $j$ after edit $r$ as a source index $s_r(j)$ in the original model and a flag $b_r(j)$ indicating whether its moments must be reset.

Initially $s_0(j)=j$ and $b_0(j)=0$. Let $p_r(j)$ be the input Gaussian that supplies the coefficients of output $j$, and let $z_r(j)$ indicate that the edit creates a new Gaussian. Each edit updates the lineage by composition:
\begin{equation}
\begin{aligned}
 s_r(j) &= s_{r-1}(p_r(j)),\\
 b_r(j) &= b_{r-1}(p_r(j))\lor z_r(j).
\end{aligned}
\label{eq:compose}
\end{equation}
Pruned Gaussians have no output. A surviving Gaussian retains both its source and reset flag. A child inherits the same source but sets the flag, which stays set even if later edits move that child to a different position. This rule also covers a child that is itself split within the same refinement event.

Let $W$ contain the original 45 higher-order coefficients per Gaussian and $M,V$ their two Adam moments. After the last edit $J$, LargeGS constructs the three output tables directly:
\begin{equation}
\begin{aligned}
 W'_j &= W_{s_J(j)},\\
 M'_j &= (1-b_J(j))M_{s_J(j)},\\
 V'_j &= (1-b_J(j))V_{s_J(j)}.
\end{aligned}
\label{eq:lineage}
\end{equation}
Each step of Equation~\ref{eq:compose} preserves the source of the copied coefficients and records every reset that repeated copying would apply. Equation~\ref{eq:lineage} therefore gives the same higher-order state for a fixed sequence of edits. This argument would not apply to an operation that blends appearance from several parents or uses intermediate SH values to decide which Gaussians to prune.

\subsubsection{Cost of Repeated Copies}

Let $N_r$ be the population after edit $r$. Counting only writes of higher-order coefficients and moments, the two approaches require
\begin{equation}
 B_{\mathrm{copy}}=540\sum_{r=1}^{J}N_r,\qquad B_{\mathrm{lineage}}=540N_J\quad\text{bytes}.
 \label{eq:wide}
\end{equation}
For three edits of roughly equal population $N$, the method avoids two intermediate outputs totaling approximately $1080N$ bytes. To apply the same edits to the source indices and reset flags, we use three temporary arrays of three double-precision values per Gaussian, totaling 72 bytes per Gaussian. When an event rebuilds the tables only once, there is no intermediate copy to eliminate. The original and final tables can coexist during reconstruction, so fewer writes need not imply lower peak host memory.

\subsection{Precision and Scheduling}\label{sec:memorydesign}

LargeGS uses the same allocation policy for every scene. We initially allow eight tile intersections per selected Gaussian, rounding the total up to a power of two between $2^{16}$ and $2^{26}$ entries. Subsequent views start with at least the last successful capacity. If the buffer overflows, the renderer doubles its capacity up to the same limit and repeats preprocessing rather than dropping contributions.

The CPU stores all appearance parameters and Adam moments in single precision. We use half precision only when transferring the selected higher-order coefficients to the GPU, reducing their size from 180 to 90 bytes per Gaussian. The renderer converts them back to single precision. Opacity, constant color and the gradient factors remain in single precision. We transfer eight-bit images in their original format~\cite{lichtfeld} and normalize them on the GPU. This requires one byte per color channel instead of four for normalized single-precision pixels.

To overlap host processing with GPU computation, the trainer prepares the next view while differentiating the current image. The predicted appearance and the geometry used for selection can therefore precede the latest update. This one-step lookahead and coefficient rounding can affect the training trajectory. We assess their combined impact with the other system changes by evaluating held-out views after training.

\subsection{Datasets and Experimental Design}

We use two UAV surveys from Mill19~\cite{meganerf} to study the time required to reconstruct large outdoor scenes. Building covers an elongated structure and adjoining roads. Rubble includes irregular piles of material and exposed terrain. The surveys have similar initial point counts and the same image resolution (Table~\ref{tab:workloads}), but their Gaussian populations grow at different rates. This allows us to examine how the cost of maintaining appearance changes as the models develop.

\begin{table}[!htbp]
\centering
\caption{Images and initial Gaussian populations. The MatrixCity aerial configurations use the same camera poses but different point clouds and resolutions.}
\label{tab:workloads}
\begin{adjustbox}{max width=\linewidth}
\begin{tabular}{@{}llrrr@{}}
\toprule
Dataset & Configuration & Initial Gaussians & Image size & Train/test images\\
\midrule
\multirow{2}{*}{Mill19} & Building & 1,988,574 & $1152\times864$ & 1920/20\\
 & Rubble & 2,072,189 & $1152\times864$ & 1657/21\\
\midrule
\multirow{4}{*}{MatrixCity} & Aerial-small & 2,220,135 & $1600\times900$ & 5508/113\\
 & Aerial-large & 15,540,941 & $1920\times1080$ & 5508/113\\
 & Street-small & 4,402,960 & $1000\times1000$ & 40/10\\
 & Street-full & 36,171,332 & $1000\times1000$ & 6923/142\\
\bottomrule
\end{tabular}
\end{adjustbox}
\end{table}

We order the registered Mill19 photographs by filename and hold out every 97th image on Building and every 83rd on Rubble, starting with the first. We downsample the images by four along each axis and rescale the camera intrinsics. All methods use the supplied COLMAP reconstruction~\cite{colmap}, including the registered camera poses, but exclude the held-out images from photometric training.

Four configurations of the same synthetic city in MatrixCity~\cite{matrixcity} extend the comparison to larger initial models and different viewing geometries. The aerial pair varies both resolution and point count. The street pair holds resolution fixed while expanding from a 50-frame subset to the full sequence. Within each configuration we use the same initial point cloud and image sequence for all methods.

\subsection{Comparison Protocol}

We compare LargeGS with optimized GS-Scale~\cite{gsscale}, which uses the same placement of appearance and geometry, and with GPU-only 3DGS in gsplat~\cite{kerbl3Dgaussians,gsplat2024}. The first comparison measures training speed under the same offloading policy. The second quantifies the memory and throughput tradeoff when the full model fits on the GPU. We record out-of-memory failures at the original resolution and point count.

All methods train for 30,000 updates with one image per update. We increase the SH degree from zero to three in steps of one every 1000 updates. The loss combines $0.8\mathcal L_1$ and $0.2(1-\mathrm{SSIM})$. Initial position and scale learning rates are $8\times10^{-6}$ and 0.0025 for Building and MatrixCity, and $1.6\times10^{-5}$ and 0.005 for Rubble. Density control runs at 100-step intervals between steps 500 and 15,000, with opacity resets every 3000 steps.

We use a Ryzen 9 9950X, 123\,GiB of host memory and an RTX 4090 modified to 48\,GB, with PyTorch 2.2.0, CUDA 12.1 and 16 OpenMP threads. On the AMD host, we rebuild the GS-Scale CPU optimizer and use PyTorch Adam in place of the Intel IPEX interface. For the main comparison, we run each method twice per configuration with seed 42. Training runs are serial and have no imposed GPU memory limit. Both street configurations reuse GS-Scale measurements with the same hardware, inputs and evaluator.

We measure elapsed time from launch through final saving and native validation. All methods save after the last optimizer update. Speedup is the ratio of mean training times. We sample GPU memory and host resident set size (RSS) at 1\,Hz and average the two run peaks. The GPU peak for each run is the larger of peak process memory and the maximum decrease in free device memory since launch. Sampling may miss brief peaks.

A common evaluator renders all held-out views after training, outside the timed interval. We average peak signal-to-noise ratio (PSNR), structural similarity (SSIM)~\cite{ssim} and learned perceptual image patch similarity (LPIPS)~\cite{lpips} across test images and then across runs.

We first compare GS-Scale and the LargeGS pipeline with explicit SH gradients and repeated copying in both systems. We then hold the LargeGS renderer, image transfer and buffer policy fixed to measure the additional effects of factored gradients and lineage-based refinement.

\subsection{Measuring View Locality}\label{sec:surveyprotocol}

We use two comparisons to distinguish the effect of camera position and orientation from that of model size. Within each Mill19 survey we hold the trained model and resolution fixed and vary the camera. Between the two MatrixCity aerial configurations we keep the same 113 camera poses but change the input point cloud and resolution together. The latter comparison shows how the same set of views samples two different reconstructions; it does not isolate resolution from point density.

For each final LargeGS model, we count the Gaussians selected by the common evaluator's frustum test at every held-out camera. This test precedes compositing, so a selected Gaussian can be occluded. We average counts across cameras and the two trained models within each configuration. For the Mill19 examples, we average the two counts for each camera and show the views with the smallest and largest means, irrespective of image quality.

We use the observed counts to compare two hypothetical gradient transfers for exactly the same view. At degree three, returning explicit gradients for $M$ selected Gaussians would require $192M$ bytes, compared with $24M$ bytes for the factored representation. For comparison, a single full write of the higher-order appearance tables would require $540N$ bytes at the final population $N$. These estimates describe the final models. The held-out images did not enter optimization, and no backward pass was timed on them.

\section{Results}\label{sec:results}

\subsection{Training Time and GPU Memory}\label{sec:outcomes}

LargeGS trained faster than GS-Scale in all six configurations, with speedups ranging from $1.53\times$ to $2.11\times$ (Table~\ref{tab:threeway}). On the two Mill19 surveys, the time saved amounted to 31.4 minutes per reconstruction on Building and 21.1 minutes on Rubble. Both offloaded systems completed all six configurations. The GPU-only trainer completed four.

\begin{table}[!htbp]
\centering
\small
\setlength{\tabcolsep}{3pt}
\caption{Training results by dataset and configuration. Each entry averages two 30,000-step runs. Init. is the initial population in millions; GPU is the mean sampled peak in GiB. Bold indicates the best result per configuration; arrows indicate the preferred direction. OOM denotes insufficient memory on the 48\,GB GPU.}
\label{tab:threeway}
\centering
\begin{adjustbox}{max width=\linewidth}
\begin{tabular}{@{}llrlrrrrr@{}}
\toprule
Dataset & Configuration & Init. & Method & Time (s) $\downarrow$ & GPU $\downarrow$ & PSNR (dB) $\uparrow$ & SSIM $\uparrow$ & LPIPS $\downarrow$\\
\midrule
\multirow{6}{*}{Mill19} & \multirow{3}{*}{Building} & \multirow{3}{*}{1.989} & GPU-only 3DGS & \textbf{1530.15} & 11.342 & \textbf{20.5315} & 0.70148 & 0.30727\\
 &  &  & GS-Scale & 3581.12 & 4.271 & 20.4934 & 0.70098 & 0.30840\\
 &  &  & LargeGS & 1698.49 & \textbf{4.234} & 20.5167 & \textbf{0.70163} & \textbf{0.30705}\\
\cmidrule(l){2-9}
 & \multirow{3}{*}{Rubble} & \multirow{3}{*}{2.072} & GPU-only 3DGS & \textbf{1128.47} & 8.679 & 24.7217 & 0.74888 & 0.27944\\
 &  &  & GS-Scale & 2655.27 & 3.097 & 24.7010 & 0.74848 & 0.28015\\
 &  &  & LargeGS & 1388.31 & \textbf{2.803} & \textbf{24.8861} & \textbf{0.75058} & \textbf{0.27873}\\
\midrule
\multirow{12}{*}{MatrixCity} & \multirow{3}{*}{Aerial-small} & \multirow{3}{*}{2.220} & GPU-only 3DGS & 2695.72 & 24.979 & 25.6404 & 0.76282 & 0.34399\\
 &  &  & GS-Scale & 3318.61 & \textbf{6.336} & \textbf{25.6503} & \textbf{0.76283} & \textbf{0.34361}\\
 &  &  & LargeGS & \textbf{1744.18} & 6.505 & 25.6355 & 0.76278 & 0.34363\\
\cmidrule(l){2-9}
 & \multirow{3}{*}{Aerial-large} & \multirow{3}{*}{15.541} & GPU-only 3DGS & OOM (2/2) & --- & --- & --- & ---\\
 &  &  & GS-Scale & 6076.80 & 13.336 & 27.7964 & 0.84456 & 0.22218\\
 &  &  & LargeGS & \textbf{3975.26} & \textbf{10.541} & \textbf{27.8103} & \textbf{0.84503} & \textbf{0.22150}\\
\cmidrule(l){2-9}
 & \multirow{3}{*}{Street-small} & \multirow{3}{*}{4.403} & GPU-only 3DGS & \textbf{969.71} & 8.250 & 21.3736 & 0.74031 & \textbf{0.35188}\\
 &  &  & GS-Scale & 2648.61 & 8.172 & \textbf{21.8792} & \textbf{0.74794} & 0.35363\\
 &  &  & LargeGS & 1521.89 & \textbf{5.231} & 21.8606 & 0.74107 & 0.35588\\
\cmidrule(l){2-9}
 & \multirow{3}{*}{Street-full} & \multirow{3}{*}{36.171} & GPU-only 3DGS & OOM (2/2) & --- & --- & --- & ---\\
 &  &  & GS-Scale & 4690.01 & 40.907 & 18.8224 & 0.62825 & 0.69934\\
 &  &  & LargeGS & \textbf{2957.74} & \textbf{21.242} & \textbf{18.8759} & \textbf{0.63047} & \textbf{0.69512}\\
\bottomrule
\end{tabular}
\end{adjustbox}
\end{table}

On Building and Rubble, LargeGS retained 90.1\% and 81.3\% of GPU-only throughput while using 37.3\% and 32.3\% of its mean peak GPU memory, respectively. The ordering differed between the two smaller MatrixCity configurations. On Street-small, GPU-only training finished first, whereas on Aerial-small, LargeGS trained $1.55\times$ as fast as the GPU-only system. Aerial-small was also the only configuration where LargeGS used more GPU memory than GS-Scale (6.50 versus 6.34\,GiB).

The two largest initial models exceeded the capacity of GPU-only training at different stages. On Aerial-large, the optimizer ran out of memory as density control added Gaussians. On Street-full, backpropagation exhausted device memory. At the original point counts and resolutions, LargeGS trained $1.53\times$ and $1.59\times$ as fast as GS-Scale, respectively. On Street-full, mean peak GPU memory also fell from 40.91 to 21.24\,GiB.

\subsection{Held-Out Image Quality}

\begin{figure}[!htbp]
\centering
\includegraphics[width=\linewidth]{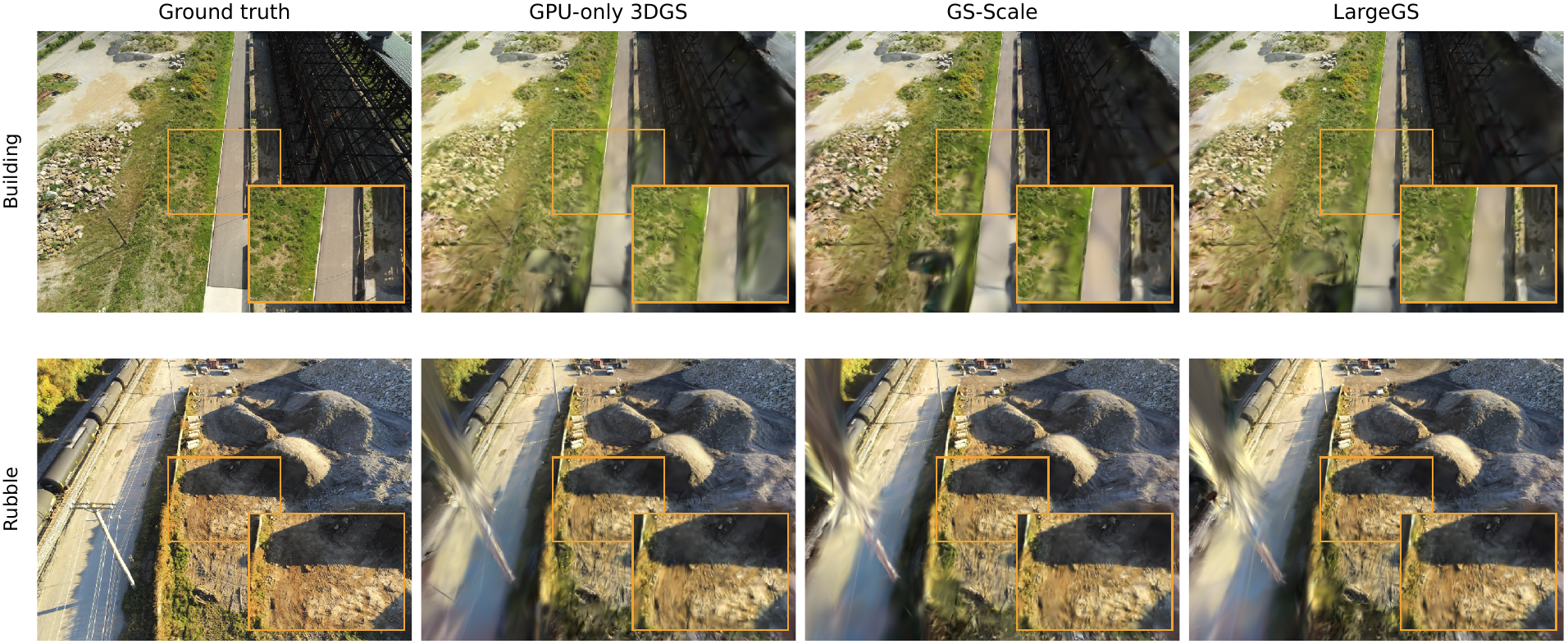}
\caption{Held-out UAV photographs and novel views rendered by the three systems on Mill19. Insets show the same central crop in each column.}
\label{fig:uavqualitative}
\end{figure}

LargeGS and GS-Scale achieved similar overall image quality on held-out views (Table~\ref{tab:threeway}). Figure~\ref{fig:uavqualitative} shows where all three methods recover the same features and where detail is lost. On Building, the boundary between pavement and vegetation remains visible, but structural members in shadow are less distinct than in the photograph. On Rubble, the renderings reproduce the arrangement of the piles but lose detail near the left image boundary.

\subsection{Model Size, Training Time and Memory}

\begin{figure}[!htbp]
\centering
\includegraphics[width=\linewidth]{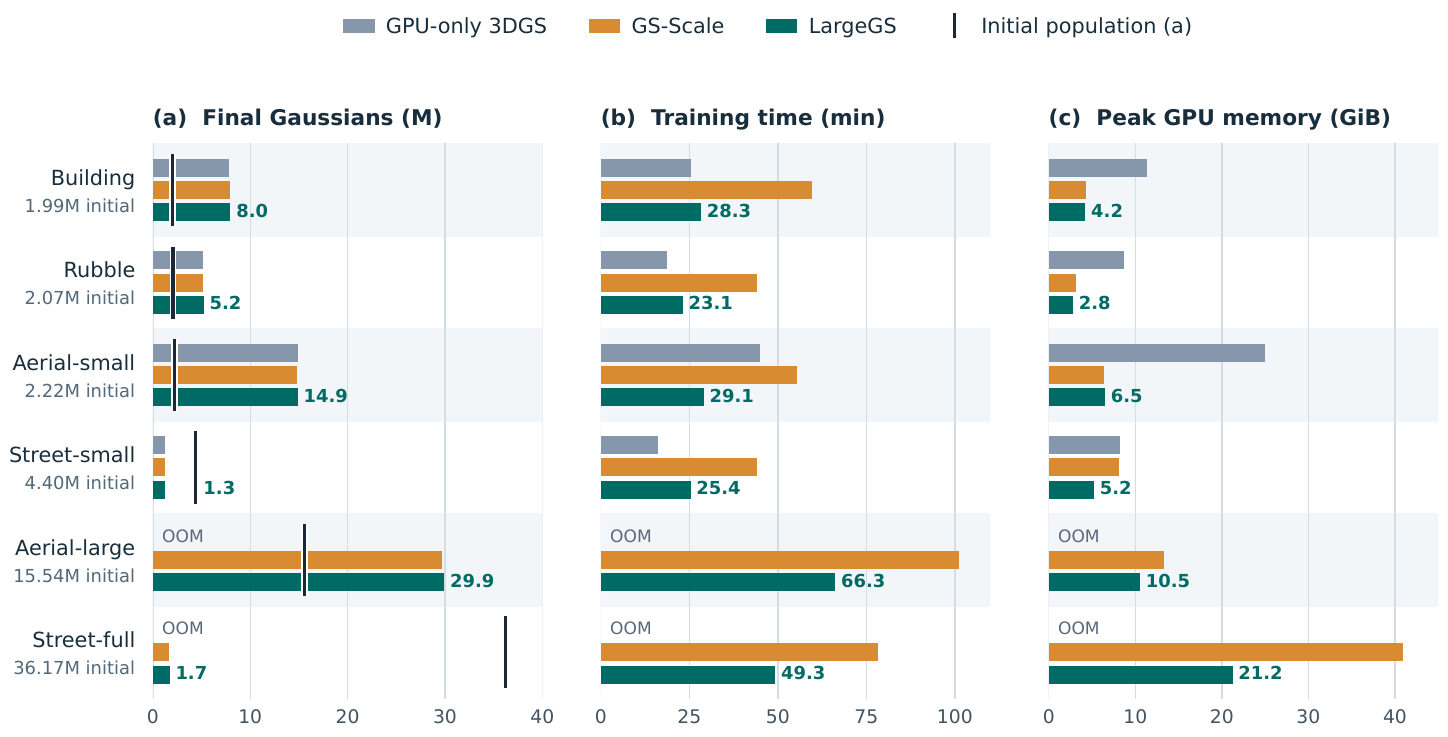}
\caption{Model size and training cost across six configurations ordered by initial Gaussian count. (a) Bars show final populations; vertical marks show the shared initial population. (b) Elapsed time for 30,000 updates. (c) Sampled peak GPU memory. Bars are means of two runs; numeric labels identify LargeGS results. OOM indicates that GPU-only training exhausted memory in both runs.}
\label{fig:scalecost}
\end{figure}

The configuration with the longest training time differed from the one with the highest peak GPU memory (Figure~\ref{fig:scalecost}). Aerial-large grew from 15.54 to 29.94 million Gaussians with LargeGS and took 66.3 minutes to train. Street-full started with 36.17 million Gaussians but ended with only 1.73 million. It finished 17 minutes sooner, yet used twice as much GPU memory at peak. The final population alone therefore gives an incomplete picture of the resources needed during training.

Building and Rubble illustrate how model growth can differ even at the same resolution. Both began with about two million Gaussians. By step 7500, Building had 4.91 million and Rubble 4.03 million. At the last refinement, copying the higher-order appearance state once would write 4.31\,GB on Building and 2.82\,GB on Rubble.

The reduction in GPU memory came with different host memory costs across surveys (Table~\ref{tab:hostsummary}). LargeGS used more host memory than GS-Scale on both Mill19 surveys and both MatrixCity aerial configurations, but less on the two street configurations. On Aerial-large, mean peak host memory rose from 57.30 to 64.58\,GiB. On Street-full it fell from 90.30 to 66.46\,GiB.

\begin{table}[!htbp]
\centering
\small
\setlength{\tabcolsep}{4pt}
\caption{Mean final population and mean peak host memory over two runs. Bold marks the lowest host memory use among methods that completed training. Dashes indicate GPU memory exhaustion.}
\label{tab:hostsummary}
\centering
\begin{adjustbox}{max width=\linewidth}
\begin{tabular}{@{}llrrrrrr@{}}
\toprule
 & & \multicolumn{3}{c}{Final Gaussians (millions)} & \multicolumn{3}{c}{Host RSS (GiB) $\downarrow$}\\
\cmidrule(lr){3-5}\cmidrule(lr){6-8}
Dataset & Configuration & GPU-only & GS-Scale & LargeGS & GPU-only & GS-Scale & LargeGS\\
\midrule
\multirow{2}{*}{Mill19} & Building & 7.850 & 7.919 & 7.975 & \textbf{3.09} & 16.97 & 17.84\\
 & Rubble & 5.116 & 5.108 & 5.223 & \textbf{3.11} & 11.87 & 12.89\\
\midrule
\multirow{4}{*}{MatrixCity} & Aerial-small & 14.883 & 14.828 & 14.897 & \textbf{4.19} & 30.12 & 32.50\\
 & Aerial-large & --- & 29.735 & 29.935 & --- & \textbf{57.30} & 64.58\\
 & Street-small & 1.207 & 1.207 & 1.268 & \textbf{1.75} & 12.35 & 9.15\\
 & Street-full & --- & 1.634 & 1.731 & --- & 90.30 & \textbf{66.46}\\
\bottomrule
\end{tabular}
\end{adjustbox}
\end{table}

\subsection{How Much of the Model Does One Camera Select?}\label{sec:viewcost}

\begin{figure}[!htbp]
\centering
\includegraphics[width=0.84\linewidth]{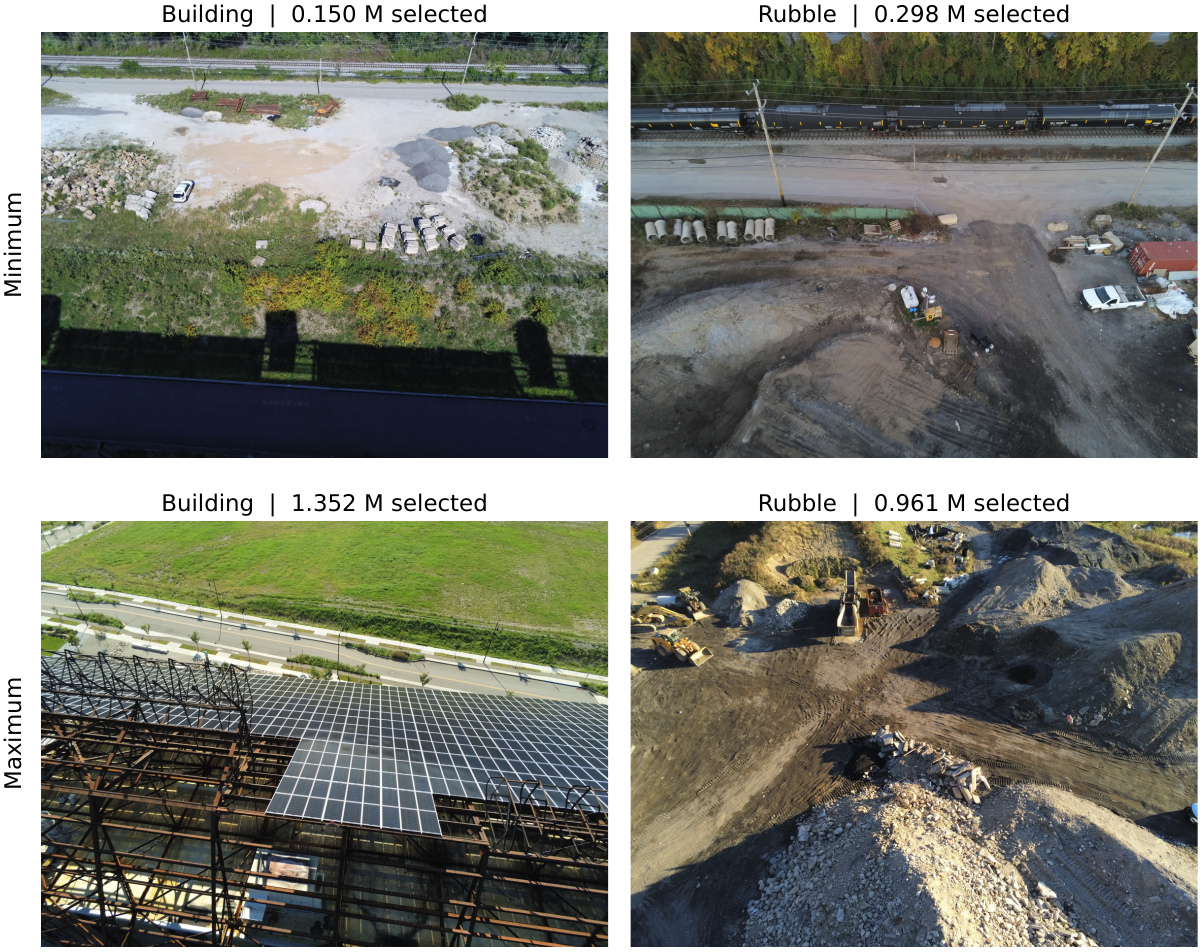}
\caption{UAV photographs at the held-out camera positions with the smallest (top) and largest (bottom) Gaussian selections in each Mill19 survey. Counts are averaged over the two final LargeGS models before identifying the extrema. All photographs have the same evaluation resolution of $1152\times864$.}
\label{fig:extent}
\end{figure}

Even with the model and image resolution fixed, the number of Gaussians selected for rendering varied substantially within each UAV survey (Figure~\ref{fig:extent}). On Building, the smallest selection contained about 150,000 Gaussians and the largest 1.35 million, a ninefold difference. On Rubble the corresponding counts were 298,000 and 961,000. In both surveys, the views with the largest selections include substantial foreground structures or terrain. The counts reflect the camera frustum and the learned distribution of Gaussians, not a measurement of ground area.

Building and Aerial-large illustrate why the population of the full model and the subset selected by a camera must be considered separately (Table~\ref{tab:viewcost}). Aerial-large contains 3.75 times as many Gaussians, but the mean fraction selected per camera falls from 10.61\% to 2.59\% (Table~\ref{tab:viewcost}). The estimated SH gradient volume per view is therefore 8.4\% smaller on Aerial-large, whereas one full write of its higher-order appearance tables requires 16.17 rather than 4.31\,GB. The same ordering occurs within MatrixCity: Street-small has fewer than one-tenth as many Gaussians as Aerial-small but a larger mean selection per view.

\begin{table}[!htbp]
\centering
\caption{View locality in the final LargeGS models. Total and selected populations are in millions. The gradient columns estimate the data returned for a single view at SH degree three. The last column gives the size of one complete copy of the higher-order coefficients and their Adam moments. Data volumes use decimal units.}
\label{tab:viewcost}
\centering
\small
\begin{adjustbox}{max width=\linewidth}
\begin{tabular}{@{}llrrrrrr@{}}
\toprule
 & & \multicolumn{3}{c}{Gaussian population} & \multicolumn{2}{c}{SH gradients (MB/view)} & Host state\\
\cmidrule(lr){3-5}\cmidrule(lr){6-7}\cmidrule(l){8-8}
Dataset & Configuration & Total & Selected & Share & Explicit & Factored & Copy (GB)\\
\midrule
\multirow{2}{*}{Mill19} & Building & 7.975 & 0.846 & 10.61\% & 162.48 & \textbf{20.31} & 4.31\\
 & Rubble & 5.223 & 0.611 & 11.69\% & 117.27 & \textbf{14.66} & 2.82\\
\midrule
\multirow{4}{*}{MatrixCity} & Aerial-small & 14.897 & 0.417 & 2.80\% & 80.13 & \textbf{10.02} & 8.04\\
 & Aerial-large & 29.935 & 0.775 & 2.59\% & 148.81 & \textbf{18.60} & 16.17\\
 & Street-small & 1.268 & 0.528 & 41.65\% & 101.43 & \textbf{12.68} & 0.68\\
 & Street-full & 1.731 & 0.358 & 20.70\% & 68.79 & \textbf{8.60} & 0.93\\
\bottomrule
\end{tabular}
\end{adjustbox}
\end{table}

The two aerial configurations use the same camera poses. Their mean selected fractions were close (2.80\% and 2.59\%), but the absolute number of selected Gaussians rose from 417,000 to 775,000. For these views, the estimated size of a factored gradient return rose from 10.02 to 18.60\,MB. Thus the selected fraction alone does not describe the amount of data exchanged, even when the camera positions are unchanged.

\subsection{Ablation of the Proposed Methods}\label{sec:ablation}

\subsubsection{Cumulative Effects on Training Time}
Table~\ref{tab:cumulative} separates the change in training pipeline from the two algorithmic changes. The first two rows of each group use explicit SH gradients and repeated copying. The next two rows introduce factored gradients and then lineage-based refinement, keeping the LargeGS renderer, image transfer and workspace policy fixed.
\begin{table}[!htbp]
\centering
\small
\setlength{\tabcolsep}{3pt}
\caption{Cumulative ablation at 30,000 updates. Speedup is relative to GS-Scale; GPU denotes peak memory in GiB. Each intermediate Aerial-large variant uses one run. All other rows average two runs. The first and last rows reuse Table~\ref{tab:threeway}. Bold indicates the best result per group.}
\label{tab:cumulative}
\centering
\begin{adjustbox}{max width=\linewidth}
\begin{tabular}{@{}lllrrrrrr@{}}
\toprule
Backbone & SH gradients & Refinement & Time (s) $\downarrow$ & Speedup $\uparrow$ & GPU $\downarrow$ & PSNR (dB) $\uparrow$ & SSIM $\uparrow$ & LPIPS $\downarrow$\\
\midrule
\multicolumn{9}{@{}l}{\textit{Mill19: Building}}\\
GS-Scale & Explicit & Copy & 3581.12 & $1.00\times$ & 4.271 & 20.4934 & 0.70098 & 0.30840\\
LargeGS & Explicit & Copy & 2318.10 & $1.54\times$ & 4.598 & 20.5244 & 0.70197 & 0.30706\\
LargeGS & Factored & Copy & 1763.89 & $2.03\times$ & 4.368 & \textbf{20.5356} & \textbf{0.70264} & \textbf{0.30504}\\
LargeGS & Factored & Lineage & \textbf{1698.49} & $\mathbf{2.11}\times$ & \textbf{4.234} & 20.5167 & 0.70163 & 0.30705\\
\midrule
\multicolumn{9}{@{}l}{\textit{MatrixCity: Aerial-large}}\\
GS-Scale & Explicit & Copy & 6076.80 & $1.00\times$ & 13.336 & 27.7964 & 0.84456 & 0.22218\\
LargeGS & Explicit & Copy & 4887.86 & $1.24\times$ & 11.270 & \textbf{27.8594} & \textbf{0.84544} & \textbf{0.22050}\\
LargeGS & Factored & Copy & 4238.99 & $1.43\times$ & 11.334 & 27.8104 & 0.84500 & 0.22150\\
LargeGS & Factored & Lineage & \textbf{3975.26} & $\mathbf{1.53}\times$ & \textbf{10.541} & 27.8103 & 0.84503 & 0.22150\\
\bottomrule
\end{tabular}
\end{adjustbox}
\end{table}
With explicit gradients and repeated copying, the LargeGS pipeline reduced training time relative to GS-Scale by 35.3\% and 19.6\% on Building and Aerial-large, respectively. These differences measure the pipeline as a whole, not the renderer alone.
On this fixed pipeline, factored SH gradients reduced training time by 23.9\% and 13.3\%, respectively. Lineage-based refinement then reduced the remaining time by 3.7\% and 6.2\%. Together, the two algorithms saved 26.7\% and 18.7\% relative to the LargeGS control with explicit gradients and repeated copying.

Two controls help explain the pipeline's resource use. On Building, adaptive allocation reduced peak reserved GPU memory from 2244 to 1016\,MiB during the first 128 updates, before refinement began. In separate 30,000-step comparisons under matched nominal GPU memory budgets, transferring eight-bit rather than normalized single-precision images yielded $1.045\times$ and $1.018\times$ speedups on Aerial-small and Aerial-large, respectively. Each comparison used two runs per variant, with the single-precision results taken from earlier runs.

\subsubsection{Factored SH Gradient Representation}\label{sec:ablation-sh}

Does transferring fewer gradient values save time once the CPU has to reconstruct them? On Aerial-small, we compared explicit SH gradients with the factored representation using the same renderer and refinement algorithm. Both variants transferred images in single precision. Factoring the gradients and reconstructing them inside the CPU optimizer reduced mean training time by 12.77\%, or 4.4 minutes per reconstruction (Table~\ref{tab:shpath}). Mean peak GPU memory fell from 6.97 to 5.96\,GiB and mean peak host memory from 34.06 to 30.70\,GiB.

\begin{table}[!htbp]
\centering
\caption{SH gradient representation on Aerial-small. Each row averages two 30,000-step runs. Quality metrics cover all 113 held-out views. Bold marks the better result for each metric.}
\label{tab:shpath}
\centering
\begin{adjustbox}{max width=\linewidth}
\begin{tabular}{@{}lrrrrr@{}}
\toprule
SH gradients & Time (s) $\downarrow$ & Final (M) & PSNR (dB) $\uparrow$ & SSIM $\uparrow$ & LPIPS $\downarrow$\\
\midrule
Explicit & 2068.29 & 14.931 & \textbf{25.6610} & \textbf{0.76300} & 0.34363\\
Factored & \textbf{1804.16} & 14.919 & 25.6387 & 0.76282 & \textbf{0.34336}\\
\bottomrule
\end{tabular}
\end{adjustbox}
\end{table}

A separate pair of complete aerial runs tested whether the location of gradient reconstruction mattered. Both variants transferred the same six values at degree three. Expanding the gradients into a dense host table before optimization took 2133.37\,s, compared with 2031.74\,s when the optimizer reconstructed them directly. The 4.76\% reduction in this pair shows that the intermediate table carries a cost even after the communication volume has been reduced.

\subsubsection{Lineage-Based Refinement}\label{sec:ablation-lineage}

On Building, the Gaussian population grew fourfold, but refinement ended halfway through training. With factored gradients enabled, lineage-based refinement saved 65.40\,s per reconstruction (3.71\%). Table~\ref{tab:lineagecontrol} examines the memory cost of this last step in Table~\ref{tab:cumulative}. Mean peak host memory rose from 11.25 to 17.84\,GiB, although the final Gaussian populations differed by only 0.3\%.

\begin{table}[!htbp]
\centering
\caption{Refinement on Building with the renderer, gradient path and workspace policy fixed. Each row averages two 30,000-step runs. GPU and host RSS are mean sampled peaks in GiB. Bold marks the better result for each metric.}
\label{tab:lineagecontrol}
\centering
\begin{adjustbox}{max width=\linewidth}
\begin{tabular}{@{}lrrrrrrr@{}}
\toprule
Refinement & Time (s) & Final (M) & GPU & Host RSS & PSNR & SSIM & LPIPS\\
\midrule
Repeated copying & 1763.89 & 8.000 & 4.368 & \textbf{11.25} & \textbf{20.5356} & \textbf{0.70264} & \textbf{0.30504}\\
Lineage & \textbf{1698.49} & 7.975 & \textbf{4.234} & 17.84 & 20.5167 & 0.70163 & 0.30705\\
\bottomrule
\end{tabular}
\end{adjustbox}
\end{table}

\section{Discussion}\label{sec:discussion}

\subsection{When Does Reducing Data Movement Save Time?}

A larger model need not require more communication for a typical camera. For the mean held-out selection, factoring the SH gradients would save about 142\,MB per view on Building and 130\,MB on Aerial-large at degree three (Table~\ref{tab:viewcost}). In contrast, one full copy of the higher-order appearance state would be almost four times as large on Aerial-large. Thus a model can place greater demands on host memory during refinement even when it requires fewer gradient values per view.

The balance also changes as the model learns view-dependent color. During the first 1000 updates, only the constant term is active and both representations require three values per Gaussian. At degree three, the explicit representation requires 48 values and the factored representation six. This difference persists after density control stops.

Lineage-based refinement depends instead on how many Gaussians the model contains and how often a sequence of edits would rewrite their appearance. Near the last refinement, a single extra copy on Building would write roughly 1.5\,GB more than on Rubble (Figure~\ref{fig:scalecost}a). Yet even a large model offers little opportunity for savings if an event changes its layout only once. The number of images in a survey alone therefore tells us little about the benefit of either method.

How much of the total saving precedes the two algorithmic changes? On Building, the difference between the two pipelines with explicit gradients and repeated copying was 21.1 of the 31.4 minutes saved overall. On Aerial-large it was 19.8 of 35.0 minutes (Table~\ref{tab:cumulative}). These differences account for 67\% and 57\% of the observed time savings in this order of comparison. They reflect the combined effect of renderer choice, data transfer and memory management. The experiment does not isolate the contribution of any one of these components.

\subsection{Implications for UAV Reconstruction}

For a survey that fits on a workstation GPU, the practical question is how much extra time it takes to free device memory. On Building, offloading with GS-Scale added 34.2 minutes relative to GPU-only training. With LargeGS, the difference narrowed to 2.8 minutes. On Rubble the corresponding differences were 25.4 and 4.3 minutes. For a user processing several surveys, these differences accumulate with each reconstruction.

For larger models, the peak during training matters more than the size of the saved model. Street-full illustrates this distinction: its final population was less than one-twentieth of its initial population, yet GPU-only training ran out of memory. Conversely, Aerial-large placed increasing demands on memory as it grew. Both offloaded systems finished these workloads, with LargeGS saving about 29 minutes on Street-full and 35 minutes on Aerial-large relative to GS-Scale.

Host memory can become the limiting resource. In lineage-based refinement, the original coefficients must remain available while the trainer constructs the final tables. On Building, eliminating intermediate copies saved about a minute at the cost of 6.59\,GiB of additional peak host memory (Table~\ref{tab:lineagecontrol}). The choice between repeated copying and lineage-based refinement therefore depends on the host memory available during model growth.

\subsection{Combining View Locality with Other Scaling Strategies}

Spatial partitioning and host offloading address different limits on the size of a reconstruction. Dividing a survey into cells~\cite{vastgaussian,hug} reduces the number of Gaussians that a refinement in one cell can affect. For a camera looking entirely within that cell, the number of Gaussians selected for rendering might change very little. In this case, partitioning would reduce the cost of rebuilding appearance tables more than the cost of returning a view's gradients. A camera near a cell boundary poses a different problem because training several local models may require the same observation more than once.

Overlap between successive UAV images also creates opportunities for reuse. A cache such as that in CLM~\cite{clm2026} can retain Gaussian attributes for several views. Those views need not share an SH gradient: both the direction to the Gaussian and the color derivative can change as the camera moves. Combining the two approaches would therefore require a choice between accumulating coefficient gradients on the GPU and transferring several sets of factors to the host.

For example, if one Gaussian contributes to $k$ views in a batch at degree three, sending one set of factors for each view requires $6k$ values. Returning a single accumulated coefficient gradient requires 48 values. Ignoring indices, the two representations are equal in size at eight contributing views. This comparison concerns the gradient values for one Gaussian, not the batch size or an empirical crossover in training speed. It suggests that the number of views sharing a Gaussian would be a useful quantity to measure when extending LargeGS to multi-view updates.

\subsection{Scope and Limitations}

Our evaluation concerns perspective inspection within a registered survey. A roof edge can appear sharp in a synthesized view even when its elevation is wrong. Measuring geometric accuracy requires independent observations or control points~\cite{rsreview2026}, and orthographic mapping requires additional tests of occlusions and seams~\cite{orthogs2026}. The held-out views also come from the same survey, so they do not test changes in illumination or surface conditions between flights.

The two methods preserve the coefficient gradients for a given view and the inheritance rules for a given sequence of edits. A complete training run can nevertheless follow a different trajectory because of coefficient rounding, one-step lookahead and floating-point accumulation order. We measured repeated runs with one seed on a single workstation. The balance between communication, host memory access and rendering may differ on systems with other CPU, GPU and interconnect bandwidths.

\section{Conclusions}

The number of Gaussians in a survey and the number selected by a camera need not grow together. In our experiments, the larger MatrixCity aerial model contained 3.75 times as many Gaussians as Mill19 Building, yet its held-out cameras selected fewer on average. LargeGS adapts appearance transfers and temporary rendering storage to each view while keeping the full appearance model in host memory. Within this pipeline, two algorithms address distinct costs. Factored SH gradients reduce the information returned for each selected Gaussian, while lineage-based refinement avoids repeated copies of the full appearance tables. Both methods preserve the number of trainable coefficients per Gaussian.

Across six Mill19 and MatrixCity configurations, LargeGS achieved $1.53$--$2.11\times$ speedups over GS-Scale with similar overall image quality on held-out views. With explicit gradients and repeated copying, the LargeGS pipeline reduced training time by 35.3\% on Building and 19.6\% on Aerial-large relative to GS-Scale. Adding the two algorithms to that pipeline reduced the remaining time by 26.7\% and 18.7\%, respectively. On the two Mill19 surveys, LargeGS retained 81--90\% of GPU-only throughput while using roughly one-third of its mean peak GPU memory. On the larger MatrixCity aerial configuration, where GPU-only training ran out of memory, LargeGS trained a model with 29.9 million Gaussians in 66.3 minutes, compared with 101.3 minutes for GS-Scale. This reduction in turnaround time came with a host memory cost: mean peak resident memory rose from 57.30 to 64.58\,GiB.

\bibliographystyle{unsrtnat}
\bibliography{refs}
\end{document}